\PassOptionsToPackage{unicode}{hyperref}
\PassOptionsToPackage{hyphens}{url}
\PassOptionsToPackage{dvipsnames,svgnames,x11names}{xcolor}
\documentclass[
  american,
  12pt,
  letterpaper,
]{article}
\usepackage{xcolor}
\usepackage[margin=1in,headheight=15pt]{geometry}
\usepackage{amsmath,amssymb}
\usepackage{iftex}
\ifPDFTeX
  \usepackage[T1]{fontenc}
  \usepackage[utf8]{inputenc}
  \usepackage{textcomp} 
\else 
  \usepackage{unicode-math} 
  \defaultfontfeatures{Scale=MatchLowercase}
  \defaultfontfeatures[\rmfamily]{Ligatures=TeX,Scale=1}
\fi
\usepackage{lmodern}
\ifPDFTeX\else
  
\fi
\IfFileExists{upquote.sty}{\usepackage{upquote}}{}
\IfFileExists{microtype.sty}{
  \usepackage[]{microtype}
  \UseMicrotypeSet[protrusion]{basicmath} 
}{}
\makeatletter
\ifx\paragraph\undefined\else
  \let\oldparagraph\paragraph
  \renewcommand{\paragraph}{
    \@ifstar
      \xxxParagraphStar
      \xxxParagraphNoStar
  }
  \newcommand{\xxxParagraphStar}[1]{\oldparagraph*{#1}\mbox{}}
  \newcommand{\xxxParagraphNoStar}[1]{\oldparagraph{#1}\mbox{}}
\fi
\ifx\subparagraph\undefined\else
  \let\oldsubparagraph\subparagraph
  \renewcommand{\subparagraph}{
    \@ifstar
      \xxxSubParagraphStar
      \xxxSubParagraphNoStar
  }
  \newcommand{\xxxSubParagraphStar}[1]{\oldsubparagraph*{#1}\mbox{}}
  \newcommand{\xxxSubParagraphNoStar}[1]{\oldsubparagraph{#1}\mbox{}}
\fi
\makeatother

\usepackage{longtable,booktabs,array}
\usepackage{calc} 
\usepackage{etoolbox}
\makeatletter
\patchcmd\longtable{\par}{\if@noskipsec\mbox{}\fi\par}{}{}
\makeatother
\IfFileExists{footnotehyper.sty}{\usepackage{footnotehyper}}{\usepackage{footnote}}
\makesavenoteenv{longtable}
\usepackage{graphicx}
\makeatletter
\newsavebox\pandoc@box
\newcommand*\pandocbounded[1]{
  \sbox\pandoc@box{#1}%
  \Gscale@div\@tempa{\textheight}{\dimexpr\ht\pandoc@box+\dp\pandoc@box\relax}%
  \Gscale@div\@tempb{\linewidth}{\wd\pandoc@box}%
  \ifdim\@tempb\p@<\@tempa\p@\let\@tempa\@tempb\fi
  \ifdim\@tempa\p@<\p@\scalebox{\@tempa}{\usebox\pandoc@box}%
  \else\usebox{\pandoc@box}%
  \fi%
}
\def\fps@figure{htbp}
\makeatother

\NewDocumentCommand\citeproctext{}{}

\makeatletter
 \let\@cite@ofmt\@firstofone
 \def\@biblabel#1{}
 \def\@cite#1#2{{#1\if@tempswa , #2\fi}}
\makeatother
\newlength{\cslhangindent}
\newlength{\csllabelwidth}
\newenvironment{CSLReferences}[2] 
 {\begin{list}{}{%
  \setlength{\itemindent}{0pt}
  \setlength{\leftmargin}{0pt}
  \setlength{\parsep}{0pt}
  \ifodd #1
   \setlength{\leftmargin}{\cslhangindent}
   \setlength{\itemindent}{-1\cslhangindent}
  \fi
  \setlength{\itemsep}{#2\baselineskip}}}
 {\end{list}}
\usepackage{calc}

\ifLuaTeX
\usepackage[bidi=basic,shorthands=off]{babel}
\else
\usepackage[bidi=default,shorthands=off]{babel}
\fi
\ifPDFTeX
\else

\fi
\ifLuaTeX
  \usepackage{selnolig} 
\fi

\usepackage{setspace}
\usepackage{indentfirst}
\AtBeginDocument{\raggedright\setlength{\parindent}{0.5in}}
\usepackage{titlesec}
\titleformat{\section}{\normalfont\normalsize\bfseries\filcenter}{}{0pt}{}
\titleformat{\subsection}{\normalfont\normalsize\bfseries}{}{0pt}{}
\titleformat{\subsubsection}{\normalfont\normalsize\bfseries\itshape}{}{0pt}{}
\titlespacing*{\section}{0pt}{0pt}{0pt}
\titlespacing*{\subsection}{0pt}{0pt}{0pt}
\titlespacing*{\subsubsection}{0pt}{0pt}{0pt}
\usepackage{fancyhdr}
\usepackage[labelfont=bf,labelsep=newline,textfont=it,font=normalsize,justification=raggedright,singlelinecheck=false,skip=6pt]{caption}
\usepackage{soul}

\usepackage{etoolbox}
\AtBeginEnvironment{longtable}{\singlespacing\small\setlength{\tabcolsep}{4pt}}
\usepackage{needspace}
\newenvironment{apanote}{\par\vspace{4pt}\raggedright\setlength{\parindent}{0pt}}{\par}
\AtBeginDocument{\renewcommand{\boldsymbol}[1]{\symbf{#1}}}
\makeatletter
\@ifpackageloaded{caption}{}{\usepackage{caption}}
\AtBeginDocument{%
\ifdefined\contentsname
  \renewcommand*\contentsname{Table of contents}
\else
  \newcommand\contentsname{Table of contents}
\fi
\ifdefined\listfigurename
  \renewcommand*\listfigurename{List of Figures}
\else
  \newcommand\listfigurename{List of Figures}
\fi
\ifdefined\listtablename
  \renewcommand*\listtablename{List of Tables}
\else
  \newcommand\listtablename{List of Tables}
\fi
\ifdefined\figurename
  \renewcommand*\figurename{Figure}
\else
  \newcommand\figurename{Figure}
\fi
\ifdefined\tablename
  \renewcommand*\tablename{Table}
\else
  \newcommand\tablename{Table}
\fi
}
\@ifpackageloaded{float}{}{\usepackage{float}}
\floatstyle{ruled}
\@ifundefined{c@chapter}{\newfloat{codelisting}{h}{lop}}{\newfloat{codelisting}{h}{lop}[chapter]}
\floatname{codelisting}{Listing}

\makeatother
\makeatletter
\@ifpackageloaded{caption}{}{\usepackage{caption}}
\@ifpackageloaded{subcaption}{}{\usepackage{subcaption}}
\makeatother
\usepackage{bookmark}
\IfFileExists{xurl.sty}{\usepackage{xurl}}{} 
\makeatletter
\@ifundefined{xmpquote}{}{}
\makeatother
\hypersetup{
  pdftitle={What Do Named Embedding Scores Measure? A Framework for
Validating Their Interpretation in Psychological Measurement},
  pdflang={en-US},
  colorlinks=true,
  linkcolor={black},
  filecolor={Maroon},
  citecolor={black},
  urlcolor={black},
  pdfcreator={LaTeX via pandoc}}

\author{}
\date{}
\begin{document}

\begin{center}
\vspace*{1in}
\textbf{What Do Named Embedding Scores Measure? A Framework for Validating Their Interpretation in Psychological Measurement}\\[24pt]
Jinsong Chen\\
Faculty of Education, The University of Hong Kong
\end{center}

\singlespacing
\titlespacing*{\section}{0pt}{12pt}{6pt}
\titlespacing*{\subsection}{0pt}{10pt}{3pt}
\titlespacing*{\subsubsection}{0pt}{8pt}{3pt}
\begin{center}

December 22, 2026. This paper has not been published or peer reviewed
and is not the authoritative document of record.

\end{center}
\vspace{24pt}

\begin{center}
\textbf{Author Note}
\end{center}

Jinsong Chen, Faculty of Education, The University of Hong Kong.

This work was supported by the General Research Fund (17611725) of the
Hong Kong Research Grants Council. The computations that needed graphics
processing units were performed using research computing facilities
offered by Information Technology Services, The University of Hong Kong.
The author declares no conflicts of interest.

Correspondence concerning this article should be addressed to Jinsong
Chen, Faculty of Education, Room 420, 4/F, Meng Wah Complex, The
University of Hong Kong, Pokfulam Road, Hong Kong. Email:
jinsong.chen@live.com

\newpage{}

\begin{center}
\textbf{Abstract}
\end{center}

\noindent Psychometrics measures people from their responses but usually
describes the materials they respond to by experts' codes or word
counts. Named scores derived from text embeddings describe each text on
many named coordinates, yet the usual evidence, accurate prediction of
item difficulty, reproducibility and correspondence with learners'
responses, would remain unchanged if the names were reassigned. This
study proposes a framework of three perspectives, Foundation,
Interpretation and Application, linked by one principle: evidence
unchanged when two interpretations are exchanged cannot distinguish
them. It was applied to contextual scores, which score an item's
embedding on 3,253 keywords estimated from external texts, for 337
calibrated mathematics items answered by 6,148 students. The scores kept
most of the embedding's prediction of difficulty
(\emph{R}\textsuperscript{2} = .550 against .584), as did the keyword
bank turned at random (.554). The 42 scores named by the platform's
subjects distinguished their items (area under the curve = .800, against
.553 for reassigned names) and tracked residual response associations
more strongly than 99 matched keyword sets, whereas their prediction of
difficulty was ordinary among those sets. Searching the bank by name
placed 5.02 target items among the first ten, against 1.31 for
reassigned names and 3.29 for word counts, and at least one of an item's
three highest of 42 declared names matched its recorded subjects for
.816 of items, against .568 for word counts, whereas a raw embedding
classified items by content better. The item bank informed model
choices, and performance on another bank remains untested.


\begin{center}
\textbf{Translational Abstract}
\end{center}

\noindent Tests and questionnaires are usually studied through people's
answers, while the questions themselves are described by experts' labels
or by counting their words. Language models can instead turn each
question into a long list of numbers, and some methods attach a word,
such as \emph{fraction} or \emph{division}, to each number, so that
researchers can search and describe questions by name. This study asks
how to check that such a word is the right name. Three kinds of evidence
are often offered: the numbers predict how hard questions are, they come
out alike when rebuilt from different texts, and they group together
questions that students answer alike. None of the three would change if
the words were shuffled among the numbers, so none can show that a name
is right. The study therefore separates three steps: checking the
numbers as a whole, testing the names against shuffled names, and
testing a practical use against simpler alternatives. On 337 mathematics
questions answered by more than 6,000 students, the numbers predicted
difficulty well, but so did numbers pointing in random directions. The
numbers named after the platform's topics picked out their questions far
better than shuffled names, and they found the questions on a topic, and
suggested topic names for a question, better than counting words did.
Sorting questions into broad topics, which needs no names, worked better
with the language model's own numbers. The results come from one set of
questions and remain to be checked on others.

\newpage{}

\begin{center}
\textbf{What Do Named Embedding Scores Measure? A Framework for Validating Their Interpretation in Psychological Measurement}
\end{center}

Psychometrics offers extensive methods for measuring people from their
responses. The materials to which people respond, such as test items,
lessons and questionnaires, are usually described by experts' codes or
by counts of words. Scores derived from text embeddings offer another
way: each text receives a continuous score on each of many named
coordinates, so that texts can be searched, described and compared with
ordinary quantitative methods (J. Chen, 2025; J. Chen \& Chen, 2026).
Embeddings from language models, which represent a text by several
thousand numerical coordinates, have already been adopted to anticipate
factor structure, test measurement models, estimate loadings, infer
correlations between items and map the overlap among psychological
measures (e.g., Feraco \& Toffalini, 2025; Guenole et al., 2024; Hommel
\& Arslan, 2025; Wulff \& Mata, 2025), and to predict the difficulty of
test items (e.g., Benedetto et al., 2021; S.-T. Chen \& Chen, 2026;
Scarlatos et al., 2025). Named scores attach a word to each coordinate,
such as \emph{fraction} or \emph{division}, and invite readers to
interpret the coordinate by that word. Whether this is measurement
depends on whether a score means what its name says.

Consider a researcher who looks for division items by taking those with
the highest scores on the coordinate named \emph{division}, in a bank
that also has a coordinate named \emph{multiplication}. If the two names
were exchanged, every prediction from the full set of scores, every
split-half correlation and every item grouping derived from correlations
between items would remain unchanged, whereas the researcher would
select by the other coordinate and obtain other items. A text embedding
can thus predict item difficulty accurately, reproduce reliably across
samples of reference documents and recover distinctions reflected in
learners' responses, while all three results would hold under any
assignment of names, because each uses the scores and none uses the
names. Only evidence that uses the names can show that a score measures
what its name says. Such evidence depends on the items that the score
must tell apart, and it can validate only the distinctions that its
criterion draws. In the item bank examined here, the platform files 33
items under one combined label, mental multiplication and division.
Judged against that label, the \emph{division} score appears to fail,
since it tends to rank these items below the others of their topic;
judged against the divisions written in the item texts, the same score
tends to rank the items that contain one above the others, as the
results show. This is an instance of the principle that validation
concerns a particular interpretation of scores and the evidence relevant
to it (Kane, 2013; Messick, 1995), applied to coordinates whose
interpretations are supplied by their names. Explaining difficulty by
what items demand supplies evidence of construct representation
(Embretson, 1983), yet a representation of item text can predict
difficulty from shared wording or format without its coordinates
describing what the items demand.

The question, then, is how researchers can establish what named scores
derived from text embeddings measure, and which uses that evidence
supports. This study addresses it from three perspectives. Foundation
asks whether the scores carry the embedding's information about the
items and whether they reproduce; it covers the embedding model, its
training, the construction of the scores and the prediction of item
parameters. Interpretation asks what the scores say about items and
groups of items, either with keywords as the indicators, which tests the
names and describes groups by their keywords, or with items as the
indicators, which finds groupings and compares them with learners'
responses. Application asks which decisions a researcher can base on the
named scores. One principle links the three perspectives: evidence that
stays the same when two interpretations are exchanged cannot distinguish
them. Foundation evidence stays the same when names are exchanged, so
however strong it is, it cannot stand in for Interpretation.

The study makes three contributions. First, it proposes a framework of
three perspectives that assigns each claim about named embedding scores
to the object it concerns, with the evidence that supports the claim, a
reference value for that evidence and the claims that the evidence
cannot support (Table~\ref{tbl-framework}). Second, it derives what the
scores keep and change. They keep the information in the span of the
keyword bank, whereas reweighting the bank's directions changes both the
prediction and the coordinates; reassigning names, removing each
keyword's mean over items, removing each item's mean over keywords and
standardizing each keyword across items each leave some results exactly
unchanged and change others; and score fidelity measures how far a
reweighted coordinate moves, not whether its name still holds. Third, it
demonstrates the framework on one calibrated item bank, from
construction to use, with contextual scores (CS), which express an
item's embedding as scores on keywords estimated from external texts (J.
Chen, 2025; J. Chen \& Chen, 2026). The scores kept most of the
embedding's prediction of difficulty, but so did directions without
names. The names identified their items well beyond reassigned names,
and the named scores then supported searching the bank by name and
describing items from a small declared vocabulary, where they exceeded
word counts, whereas a raw embedding or a word count classified items
into content groups better.

The study builds on three earlier reports. J. Chen (2025) introduced
contextual scores computed within each document from conditional
contextual embeddings and analyzed words as items with exploratory and
bifactor models. J. Chen \& Chen (2026) developed the fixed bank of mean
contextual embeddings used here, stated the geometry that the keyword
bank induces on the covariance of items, compared the loading geometry
of content groups with Rasch \emph{Q}\textsubscript{3}, finding a weak
association, and compared contextual scores with raw embeddings for
predicting item parameters. S.-T. Chen \& Chen (2026) predicted the
parameters of the present item bank from raw embeddings, and the present
study shares its items, calibration and responses. The present study
adds document centering, whitening and score fidelity, the test of
individual names against an external criterion with reassigned names as
its reference, the evaluation of uses that rely on the names, and the
relabeling argument that organizes the evidence. Factoring item
embeddings without responses is established (Feraco \& Toffalini, 2025;
Guenole et al., 2024; Yanitski \& Westbury, 2026), and the present study
claims no novelty for it. Among related work, Hommel \& Arslan (2025)
inferred correlations between items and scales from text alone, whereas
the present study concerns residual association after item response
models, within the platform's finest subjects. Wulff \& Mata (2025) used
embeddings of personality items, scales and construct labels to detect
jingle--jangle fallacies, in which the similarity of two scales' labels
disagrees with the similarity of their content, and to propose a more
parsimonious set of labels; the present study tests particular named
coordinates against an external criterion and follows that evidence into
predictive and practical uses. Semantic projections have been tested
against human judgments of object features (Grand et al., 2022),
semantic overlap between scales has been detected from their item texts
(Rosenbusch et al., 2020), and content-validity evidence has been
formalized (Spoto et al., 2025). Finally, restricting a model to a set
of features and removing that set have precedents in the interpretation
of machine-learning models, such as the sufficiency and
comprehensiveness of rationales (DeYoung et al., 2020), the completeness
of concept explanations (Yeh et al., 2020) and concept bottleneck models
(Koh et al., 2020); the present study applies both to calibrated item
parameters and ties them to the content evidence for the same named
scores.

Although the items examined here are mathematics items, the approach
applies to items and texts in any domain where related collections
supply the keywords and their reference contexts. The rest of this
article first presents the framework, with the construction of
contextual scores and the analytical results on which
Table~\ref{tbl-framework} rests. The item bank, models and analyses are
then described, the results follow the three perspectives in the order
of Table~\ref{tbl-framework}, and the article ends with what researchers
should report when they interpret embeddings by their names.

\section{Framework}\label{framework}

\subsection{Contextual Scores}\label{contextual-scores}

\begin{figure}[tb]

\caption{\label{fig-construction}How Contextual Scores Are Built}

\centering{

\pandocbounded{\includegraphics[keepaspectratio]{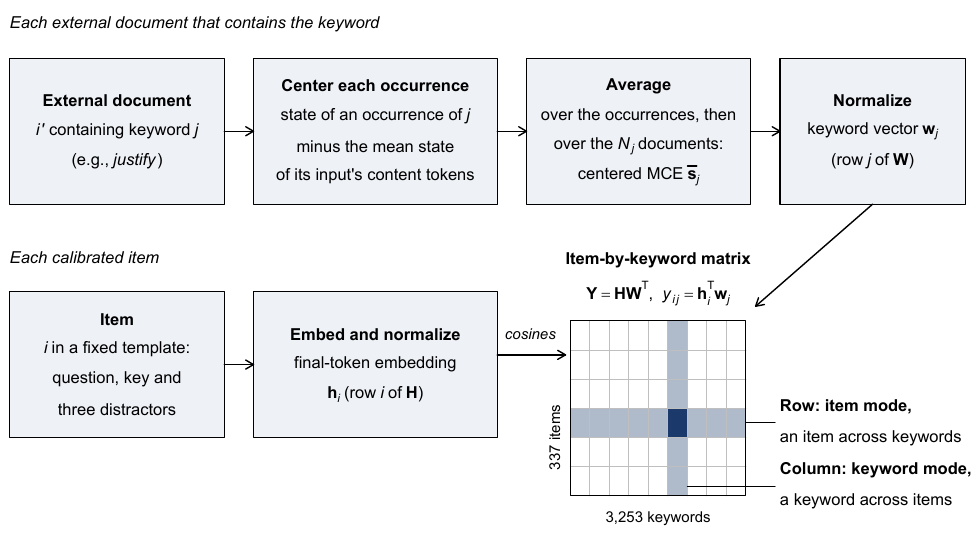}}

\begin{apanote}\singlespacing

\emph{Note.} A keyword's state at each occurrence has the mean state of
its input subtracted, and the centered states are averaged over
occurrences and documents and normalized into the keyword vector. Each
item's embedding is also normalized, and their cosines fill the
item-by-keyword matrix. MCE = mean contextual embedding.

\end{apanote}

}

\end{figure}

Figure~\ref{fig-construction} shows how contextual scores are built. The
documents scored here are test items, indexed by \(i=1,\dots,I\), and
keywords by \(j=1,\dots,J\), with \(i'\) and \(j'\) for a second one.
For each keyword \(j\) of a fixed list, an embedding model encodes every
external document \(i'\) that contains it, repeated once so that each
occurrence attends to the whole document (Springer et al., 2024), and
averages the final-layer states of \(j\)'s occurrences. The
document-centered mean contextual embedding (MCE) first subtracts from
each occurrence the mean state of the content tokens of the input that
holds it, which gives the keyword's state \(\mathbf s_{ji'}\) in the
document, and then averages over the \(N_j\) documents that contain
\(j\), each document weighted equally, as follows:
\[\bar{\mathbf s}_j=\frac{1}{N_j}\sum_{i'}\mathbf s_{ji'},\] so that it
describes what distinguishes the keyword from its surroundings and
reduces the direction that uncentered MCEs share (Ethayarajh, 2019).
Normalizing an MCE gives the keyword vector \(\mathbf w_j\). An item
\(i\) is encoded without an instruction and pooled at its final token
into a unit raw embedding \(\mathbf h_i\), and its score on keyword
\(j\) and the item-by-keyword matrix that holds every score are
\[y_{ij}=\mathbf h_i^\top\mathbf w_j,\qquad \mathbf Y=\mathbf H\mathbf W^\top,\]
where \(\mathbf H\) (\(I\times p\)) has one item embedding per row and
the keyword bank \(\mathbf W\) (\(J\times p\)) one keyword vector per
row, with \(I=337\) items, \(J=3{,}253\) keywords and \(p=4{,}096\)
coordinates, respectively. The fixed bank of mean contextual embeddings
comes from J. Chen \& Chen (2026). An item scores high on
\emph{fraction} when its embedding resembles the external contexts in
which the keyword occurs; whether the items that score highly require
fraction knowledge, or merely share its notation or wording, is the
question that the framework addresses.

\subsection{What the Scores Keep: The Keyword
Span}\label{what-the-scores-keep-the-keyword-span}

Each item's scores are a linear function of its raw embedding,
\(\mathbf y_i=\mathbf W\mathbf h_i\), where \(\mathbf y_i^\top\) is row
\(i\) of \(\mathbf Y\). Write \(\mathbf P\) for the orthogonal
projection onto the row space of \(\mathbf W\), the keyword span. Since
\(\mathbf W\mathbf h_i=\mathbf W\mathbf P\mathbf h_i\) and
\(\mathbf P\mathbf h_i=\mathbf W^{+}\mathbf y_i\), with
\(\mathbf W^{+}\) the Moore--Penrose inverse, the scores and the
projected embedding carry the same linear information. For the best
population linear predictors of an item parameter from one encoder, it
follows that
\[R^2(\mathbf A\mathbf y)\le R^2(\mathbf y)=R^2(\mathbf P\mathbf h)\le R^2(\mathbf h)\]
for any fixed linear summary \(\mathbf A\mathbf y\) of the scores, such
as a subset of keywords, a weighted sum or a set of factor scores. In
other words, the scores keep the linear information in the keyword span
and can add none. The ordering concerns population predictors. Fitted
and tuned ridge models carry no such guarantee, since the penalty and
the finite sample decide how much of the available information a fitted
model uses. The empirical comparison of the raw embedding, its
projection onto the span and the scores therefore shows how close the
fitted scores come to the raw embedding, and the steps between these
fitted models describe the comparison without dividing the loss between
the span and the weighting of its directions.

\subsection{What the Scores Change: The Metric and
Whitening}\label{what-the-scores-change-the-metric-and-whitening}

Items are compared in the metric that the keyword bank supplies, since
\[\mathbf Y\mathbf Y^\top=\mathbf H(\mathbf W^\top\mathbf W)\mathbf H^\top,\]
so choosing the keywords and their reference contexts chooses a content
perspective on the items (J. Chen \& Chen, 2026). Write the bank's
singular value decomposition as
\(\mathbf W=\mathbf U_r\mathbf S_r\mathbf V_r^\top\), with its \(r\)
nonzero singular values on the diagonal of \(\mathbf S_r\). The
whitening family replaces \(\mathbf W\) with
\[\mathbf W_\alpha=\mathbf U_r\mathbf S_r^{\alpha}\mathbf V_r^\top,\qquad 0\le\alpha\le1,\]
which keeps the span and reweights its directions: \(\alpha=1\) gives
the unwhitened scores, \(\alpha=.5\) the half-whitened and \(\alpha=0\)
the fully whitened scores, which reproduce the raw embedding's geometry
within the span, since
\(\mathbf W_0^\top\mathbf W_0=\mathbf V_r\mathbf V_r^\top=\mathbf P\).
Whitened scores are fixed linear combinations of the named scores,
\(\mathbf W_\alpha\mathbf h=(\mathbf U_r\mathbf S_r^{\alpha-1}\mathbf U_r^\top)\mathbf W\mathbf h\),
so a whitened predictor
\(\boldsymbol\gamma^\top\mathbf W_\alpha\mathbf h\) can be written in
the named coordinates with coefficients
\(\mathbf U_r\mathbf S_r^{\alpha-1}\mathbf U_r^\top\boldsymbol\gamma\),
which remain coefficients of correlated predictors. On a common column
scale, ridge regression on the scores is ridge regression on the raw
embedding with its coefficient
\(\boldsymbol\beta=\mathbf W_\alpha^\top\boldsymbol\gamma\) confined to
the span and, when \(r=J\), a penalty
\(\lambda\,\boldsymbol\beta^\top\mathbf V_r\mathbf S_r^{-2\alpha}\mathbf V_r^\top\boldsymbol\beta\)
that grows as \(1/\sigma^{2\alpha}\) along a direction whose singular
value is \(\sigma\) (Supplemental Material, Part B). Unwhitened scores
thus shrink the weakly represented directions of the span most, and
fully whitened scores shrink every direction alike. Because the
evaluation standardizes each column, this identity motivates the
observed differences between the forms without establishing their cause.

\subsection{Four Transformations and What Each Leaves
Unchanged}\label{four-transformations-and-what-each-leaves-unchanged}

Four operations on the scores are common in practice, and each leaves
some results exactly unchanged and changes others. First, reassigning
names permutes the labels of the columns of \(\mathbf Y\) while the
scores stay as they are. Every result computed from the scores without
reference to their names, such as a prediction from all of them, a
split-half correlation or an item grouping from their correlations, is
unchanged, whereas a statement that a particular named score measures
its named content is not. Second, removing each keyword's mean over the
items, \(y_{ij}-\bar y_{\cdot j}\), shifts each column by a constant.
Each keyword's AUC for a set of items and its correlation with
difficulty are unchanged, and so are ridge predictions with columns
centered within the training folds, whereas the correlations between
item profiles change, since every item loses the same profile of keyword
means, and with them the number of factors that parallel analysis
retains (12 for QW's scores as they stand and 36 after the removal; Part
D). Third, removing each item's mean over the keywords,
\(y_{ij}-\bar y_{i\cdot}\), leaves every correlation between item
profiles unchanged, since such a correlation already removes each item's
mean, whereas the marginal associations of each keyword with difficulty
or with a set of items change. Fourth, standardizing each keyword across
the items, \((y_{ij}-\bar y_{\cdot j})/\mathrm{SD}_j\) with
\(\mathrm{SD}_j\) the keyword's standard deviation over the items, keeps
each keyword's ordering of the items, so a search of the bank by that
keyword, its AUC and ridge predictions with columns standardized within
the training folds are unchanged, whereas the keywords that stand out
for one item can change, since each keyword is then read against its own
mean and spread over the bank. Each statement is exact for its
operation, and together they show that whether a result survives a
transformation depends on what the result concerns.

\subsection{Score Fidelity and Own-Keyword
Congruence}\label{score-fidelity-and-own-keyword-congruence}

Whitening moves the coordinates. Write \(\mathbf w_{\alpha,j}\) for the
vector of keyword \(j\) in \(\mathbf W_\alpha\). Its own-keyword
congruence
\(\phi_{\alpha,j}=\mathbf w_{\alpha,j}^\top\mathbf w_j/(\|\mathbf w_{\alpha,j}\|\,\|\mathbf w_j\|)\)
is Tucker's coefficient of congruence with the unwhitened keyword
vector, and its score fidelity
\(\rho_{\alpha,j}=\operatorname{COR}_i(\mathbf h_i^\top\mathbf w_{\alpha,j},\,\mathbf h_i^\top\mathbf w_j)\)
is the correlation across items between the reweighted and the original
score. Both equal one for unwhitened scores. A whitened axis is a linear
combination of keyword vectors and can contrast its keyword with
neighboring keywords, so adding, removing or merging a keyword can
change scores that bear other keywords' names. Fidelity and congruence
measure how far a reweighted coordinate moves; whether its name still
holds is shown only by evidence that uses the name.

\subsection{The Two Modes}\label{the-two-modes}

A column of \(\mathbf Y\) follows a named keyword across items, the
keyword mode, and a row describes an item across keywords, the item
mode. The two modes answer different questions about one item and about
a group of items (Table~\ref{tbl-modes}).

\Needspace*{7.6in}

\begingroup\footnotesize

{

\begin{longtable}[]{@{}
  >{\raggedright\arraybackslash}p{(\linewidth - 8\tabcolsep) * \real{0.1500}}
  >{\raggedright\arraybackslash}p{(\linewidth - 8\tabcolsep) * \real{0.1600}}
  >{\raggedright\arraybackslash}p{(\linewidth - 8\tabcolsep) * \real{0.2400}}
  >{\raggedright\arraybackslash}p{(\linewidth - 8\tabcolsep) * \real{0.1600}}
  >{\raggedright\arraybackslash}p{(\linewidth - 8\tabcolsep) * \real{0.2900}}@{}}

\caption{\label{tbl-framework}A Framework of Three Perspectives for
Validating Named Embedding Scores}

\tabularnewline

\toprule\noalign{}
\begin{minipage}[b]{\linewidth}\raggedright
Perspective and object
\end{minipage} & \begin{minipage}[b]{\linewidth}\raggedright
Question
\end{minipage} & \begin{minipage}[b]{\linewidth}\raggedright
Evidence and comparison
\end{minipage} & \begin{minipage}[b]{\linewidth}\raggedright
Reference value
\end{minipage} & \begin{minipage}[b]{\linewidth}\raggedright
Limit of inference
\end{minipage} \\
\midrule\noalign{}
\endhead
\bottomrule\noalign{}
\endlastfoot
Foundation: the joint representation & Do the scores keep the
embedding's information about item parameters, and do they reproduce? &
Cross-validated \emph{R}\textsuperscript{2} from the raw embedding and
the scores, for the unadapted and the adapted models, and from the
unadapted embedding's projection onto the keyword span; split-half
reliability & The raw embedding above, TF-IDF below, and directions
without names & Unchanged when names are exchanged, and directions
without names predicted at a similar level, so it says nothing about any
name. Split-half stability concerns this corpus, and no equivalence
margin was set. A refit without a named subset shows that the subset can
be replaced, not that the original fit does not use it. \\
Interpretation, keyword mode: the individual coordinate & Does a score
distinguish the items its name describes from the items it must be told
apart from? & AUC of subject-name keywords over the whole bank and
within the parent topic; rank among all keywords; each content group's
keywords & Names reassigned within the same area or topic; the literal
word; notation rules & A filing that merges two distinctions cannot
decide between names that share its target (25 of the 42). Recognition
does not show that a coordinate explains difficulty. \\
Interpretation, item mode: the item structure & Do groupings recovered
from text have counterparts in learners' responses? & Factor groupings,
their correspondence with the content groups, and residual associations
(\emph{Q}\textsubscript{3}) under three response models within the
platform's finest subjects; profile similarity beside raw and lexical
similarity & Random item sets and shuffles within subjects & Unchanged
when names are exchanged while the coordinates stay fixed, so it
validates groupings, not their names. Residual association does not
establish the cause of a grouping. \\
Application: the decision & Does a ranking by name recover the recorded
content at the cutoff a user inspects? & Searching the bank by name (the
first ten items) and describing one item (its three highest of 42
declared names) & Reassigned names and word counts for the same task &
Agreement with the platform's filing, measured retrospectively; nothing
about experts' time or decisions. Classification from all the scores
does not use the names. \\

\end{longtable}

}

\endgroup
\begin{apanote}

\emph{Note.} Each row names a perspective, the statistical object that
its claims concern, the evidence that this study gives for it with its
reference value, and what that evidence cannot establish. AUC = area
under the curve; TF-IDF = term frequency--inverse document frequency.

\end{apanote}

\Needspace*{2in}

\begingroup\small

{

\begin{longtable}[]{@{}
  >{\raggedright\arraybackslash}p{(\linewidth - 4\tabcolsep) * \real{0.2800}}
  >{\raggedright\arraybackslash}p{(\linewidth - 4\tabcolsep) * \real{0.3600}}
  >{\raggedright\arraybackslash}p{(\linewidth - 4\tabcolsep) * \real{0.3600}}@{}}

\caption{\label{tbl-modes}Questions That the Two Modes Answer About One
Item and About a Group of Items}

\tabularnewline

\toprule\noalign{}
\begin{minipage}[b]{\linewidth}\raggedright
Indicators
\end{minipage} & \begin{minipage}[b]{\linewidth}\raggedright
One item
\end{minipage} & \begin{minipage}[b]{\linewidth}\raggedright
A group of items
\end{minipage} \\
\midrule\noalign{}
\endhead
\bottomrule\noalign{}
\endlastfoot
Keywords, compared across items (keyword mode) & Which named scores
stand out for the item against the bank's reference values & Which
keywords distinguish a group, and how well each separates its designated
items from close alternatives \\
Items, compared across keywords (item mode) & Which items it resembles,
and how it loads on each factor & Which items group together without the
filing, and whether their residual responses covary \\

\end{longtable}

}

\endgroup

Both modes reuse one matrix, so their agreement is no independent
replication. With 337 items, a covariance matrix of the 3,253 keywords
has rank at most 336, so the keyword mode works with composites of
keywords, such as a group's characteristic keywords, and the item mode
with exploratory factors of the items. Each mode has a general component
that a correlation between its indicators keeps: in the item mode, each
keyword's mean over the items, the profile that all items share; in the
keyword mode, each item's mean over the keywords, its common level
(Cronbach \& Gleser, 1953). A general component raises the average
correlation, while individual correlations still differ in magnitude and
can differ in sign. Document centering removes most of the keyword
mode's general component before scoring. The item mode's component stays
in the exploratory factor analysis of the scores as they stand and is
removed, by the second transformation above, before item profiles are
compared with learners' responses (Method). The item bank supplies what
both modes read the scores against: the reference distribution of every
score, which says whether an item's score stands out, the content groups
and the calibrated criteria.

\subsection{Three Perspectives and the Link Between
Them}\label{three-perspectives-and-the-link-between-them}

Table~\ref{tbl-framework} sorts claims about named scores by the
perspective and object they concern. Foundation concerns the joint
representation. Its evidence is unchanged when names are exchanged, and
directions without names can predict at a similar level, so it says
nothing about any name, and a name can hold where prediction is poor;
reproducibility of the scores is needed for every use, whereas close
prediction with the raw embedding is needed only for uses that rest on
prediction. Interpretation in the keyword mode concerns the individual
coordinate, the claim that a score measures what its name says; its
evidence uses the names and is judged against names reassigned among
comparable keywords and against the items that the score must tell
apart. Interpretation in the item mode concerns the item structure; with
the coordinates held fixed, its evidence is unchanged when names are
exchanged, so it validates groupings, not their names. Application
concerns a decision, such as which items to inspect for a named content
or which names to read for one item, and compares the names with
reassigned names and with the plain alternative for the same task.

The principle that evidence unchanged when two interpretations are
exchanged cannot distinguish them covers other exchanges too.
Standardizing a keyword across items keeps its ranking of items, so a
search by that keyword is unchanged, whereas it changes which keywords
stand out for one item, so a description of the item can change, and
each direction of use needs its own test.

Three qualifications go with Table~\ref{tbl-framework}. First, the
invariance holds while the coordinates that enter an analysis stay
fixed; an analysis that selects coordinates by name, such as a
prediction from the 42 subject-name scores alone, changes when names are
reassigned. Second, a content criterion validates only the distinctions
it draws. In the item bank examined here, \emph{formula} and
\emph{substitution} name the same five items, so exchanging their names
leaves the aggregate result unchanged; a criterion must distinguish the
interpretations that a researcher wishes to validate. Third, how close
the scores must come to the raw embedding depends on the intended use,
and the tolerance belongs before the comparison; this study fixed none,
so it reports the loss with its interval and does not call the two
equivalent.

\section{Method}\label{method}

\subsection{Item Bank and Learners}\label{item-bank-and-learners}

The EEDI item bank contains four-option multiple-choice mathematics
items from a UK diagnostic-learning platform (Eedi, 2024; Wang et al.,
2020). Of the 948 items in the question pool of Tasks 3 and 4 of the
NeurIPS 2020 Education Challenge, 361 are text-only. This study uses the
AI-assisted transcriptions of an earlier study, which checked them
manually against the original images and removed six items after
calibration for negative discrimination or extreme difficulty (S.-T.
Chen \& Chen, 2026); that study predicted the bank's parameters from raw
embeddings, and the present study shares its items, calibration and
responses. Independently prepared text versions of the pool's items are
also distributed with other research (H. Chen et al., 2026a, 2026b);
they are not the texts analyzed here. Of the remaining 355 items, the
337 with at least 50 observed responses form the primary set, retaining
6,148 learners and 582,321 binary responses; the 18 sparsely answered
items, all in Fractions, were excluded because their calibrated
difficulties were too imprecise (Supplemental Material, Part E). The
responses were collected between September 2018 and May 2020 from
students roughly 7 to 18 years old (Wang et al., 2020), and the archived
calibration treats unobserved responses as missing at random. Its
one-parameter logistic (1PL) difficulty \(\hat b\), with an empirical
reliability of .978, is the target of prediction, and its two-parameter
logistic (2PL) slopes range from .09 to 3.60 (Part E). Each item enters
the embedding model as its question, key and distractors. The sample is
the available item pool, so its size was not chosen; paired 95\%
intervals for a change in \emph{R}\textsuperscript{2} have half-widths
of about .04 for the raw embedding and .05 for the scores, which sets
the size of change that the study can detect.

\subsection{External Corpus and
Keywords}\label{external-corpus-and-keywords}

A core corpus of external assessment items and worked solutions, from
MathQA (Amini et al., 2019), AQuA-RAT (Ling et al., 2017), GSM8K (Cobbe
et al., 2021), Oak National Academy's quizzes (Oak National Academy,
n.d.) and OpenStax exercises (OpenStax, n.d.), selects the keywords, and
a full corpus of 187,827 documents, which adds lesson texts, textbook
prose and Wikipedia mathematics passages, supplies their reference
contexts and the adapted models' training documents. Screening removed
EEDI matches and their external question families under a fixed rule. A
term became a keyword when it was among a document's ten highest term
frequency--inverse document frequency (TF-IDF) terms in at least ten
distinct core questions, and removing names, places, dates and labels
left 3,253 keywords, including everyday words that describe problem
situations; 670 of them carry a mathematical area (number, algebra,
geometry and measure, ratio and proportion, and probability and
statistics). The list was fixed before the embedding-model comparisons.
Part A gives the sources' licenses and the tokenization, duplicate and
screening rules.

\subsection{Embedding Models}\label{embedding-models}

QW is the open-weight Qwen3-Embedding-8B (Zhang et al., 2025), chosen
after its performance on this item bank was compared with other models
(S.-T. Chen \& Chen, 2026). Each adapted model starts from QW with a
fresh low-rank adapter (LoRA; Hu et al., 2022), trains on external
documents alone and rebuilds its keyword bank from the same keyword
list; EEDI supplies no training text, responses or parameters. The two
adapted models differ in their level of linkage with EEDI, that is,
where results on the item bank entered their development (Part C).

FC learns three retrieval tasks together: a worked solution with its
numbers hidden retrieves its item, a learning objective retrieves an
item that assesses it, and a passage retrieves its continuation. Its
tasks were chosen to answer results on the EEDI items, and its training
items were written in EEDI's template. Its three seeds' representations
were averaged into one model after their results had been read; FC
denotes this averaged model, and the mean over its seeds' results, an
endpoint fixed in advance, is reported beside it. DK learns, for each
masked external document, to place the document's own five-keyword list
closer to it than the same list with one keyword replaced; its task was
built from external documents by a fixed rule, although the question
that it asks followed FC's EEDI results. Of its five epochs, epoch 5 was
fixed in advance, and epoch 3, reported here, is a checkpoint preferred
after both had been evaluated.

\subsection{Criteria}\label{criteria}

Eedi's own tags in the release's question metadata (Wang et al., 2020),
joined to the items by question ID without text matching, place the 337
items in 16 topics and 34 finest subjects; no model assigned them. Fixed
rules, settled after earlier results on this item bank had been read and
fixed before the analyses that use them, aggregate the topics into six
content groups: Factors, multiples, powers and roots (91 items);
Arithmetic and decimals (67); Negative numbers (58); Fractions (50);
Algebra (24); and Geometry and measure (47) (Part D). The tags rest on
the same item text as the scores and so supply construct-related
evidence of content.

Learners' responses supply the second criterion through Yen's
\emph{Q}\textsubscript{3}, the correlation of two items' residuals over
their common learners (Yen, 1984), for the 53,178 pairs with at least 30
common learners. A larger \emph{Q}\textsubscript{3} indicates more
residual association between two items than the response model accounts
for, the usual sign of local dependence (LD), although a positive value
for a single pair does not establish it. Residuals were computed under
the 1PL, under the 2PL and under an exploratory two-factor 2PL, which
fitted these responses better than the unidimensional 2PL (S.-T. Chen \&
Chen, 2026), with the learners and pairs held fixed (Part D).

\subsection{Analyses}\label{analyses}

The analyses follow the rows of Table~\ref{tbl-framework} and use QW's
centered unwhitened scores unless stated otherwise.

\emph{Foundation.} Ridge regression predicted \(\hat b\) under random
ten-fold cross-validation repeated over 100 assignments, with the
penalty chosen by inner five-fold cross-validation and features
standardized within training splits; paired 95\% intervals for
differences in out-of-fold \emph{R}\textsuperscript{2} came from 2,000
bootstraps of the items, conditional on the fitted models and the
archived calibration (Part E). For each model, the raw embedding and the
scores under three centered forms were compared, beside a lexical
baseline of TF-IDF weights of the items' words; for QW, the raw
embedding's projection onto the keyword span was added (Part B also
gives it for the mean of FC's seeds). Split-half reliability compares
scores from keyword banks estimated on random halves of the full corpus
(Part B). Two controls replace the named keyword vectors by directions
without names, as many as the keywords: 3,253 unit vectors drawn at
random, and the centered keyword bank turned by a random orthogonal
matrix, which keeps every inner product among its rows and so its
singular values. Ten draws of each were scored and fitted as the named
scores are, on the same assignments, and compared with the named scores
on the same bootstrap draws of the items.

\emph{Interpretation in the keyword mode.} Each of the 42 mathematical
keywords that occur in Eedi's topic or finest-subject names of at least
five items was judged by its area under the curve (AUC) for the items
filed under that name, the probability that such an item scores higher
on the keyword than another item, beside the AUC of the word's literal
occurrence and the keyword's rank among all 3,253 keywords for the same
items. The 42 names identify 26 distinct sets of items, each counted
once in a mean. The AUC expected if names were reassigned at random
comes from the 42 names of the same mathematical area over the whole
bank, and from the names eligible within each Level 2 topic for the
items of a finest subject against the topic's other items. A fixed
example compares \emph{division} and \emph{multiplication} for the 33
items filed under Mental Multiplication and Division against the items
outside the topic Basic Arithmetic and the other items inside it, with
95\% intervals from 9,999 bootstrap draws of the 243 template families
(i.e., items that repeat one wording with different numbers). Because
that label merges two operations, the two scores were also judged
against a second criterion, the 37 items that contain a written division
(i.e., a division sign or a slash after a closing bracket in the
question, key or distractors), whatever their filing. The same 42 scores
were compared with 99 matched sets, in each of which every name is
replaced by a keyword of the same mathematical area and document-count
band (below 1,000, 1,000 to 2,999, 3,000 to 9,999, and 10,000 or more
reference documents), drawn without replacement and excluding the 42.
The matched sets are the reference for content, for residual association
and for the prediction of difficulty from the 42 scores alone; refitting
the full model without the 42 asks whether the other coordinates can
replace them, a question without such a reference. Each content group's
keywords are those with the largest group contrast
\(t_{jg}=\bar y_{gj}-\bar y_{-g,j}\), a keyword's mean score on the
group's items minus that on the other items. Recognition was also
computed under the whitened forms and for the adapted models.

\emph{Interpretation in the item mode.} An exploratory factor analysis
of the items, with the keywords as observations, was fitted without the
content groups, with parallel analysis (Horn, 1965), minimum-residual
estimation and oblimin rotation (Revelle, 2025); each item belongs to
its strongest factor, and the keywords that score highest on a factor
name its grouping. The groupings were compared with the content groups
by the adjusted Rand index (ARI; Hubert \& Arabie, 1985) and with
responses by the \emph{Q}\textsubscript{3} contrast, the mean
\emph{Q}\textsubscript{3} of pairs in the same grouping minus that of
pairs in different groupings. To ask whether the groupings carry
residual association beyond the platform's finest classification, the
contrast was computed over the 2,510 pairs of items with identical
finest subjects from different template families, in 30 subjects, and
read against 9,999 shuffles of items within subjects. Over the same
pairs, profile similarity, the correlation of two items' scores across
keywords after each keyword's mean over items is removed, was correlated
with \emph{Q}\textsubscript{3} within subjects, beside raw-embedding and
TF-IDF similarity, and its partial correlation given raw-embedding
similarity was computed.

\emph{Application.} Two uses rely on the names. Searching the bank by
name ranks the items by one of the 42 scores and counts the items of its
target among the first ten, each of the 26 targets counted once.
Describing one item lists its three highest of the 42 scores, each
standardized across the 337 items, and asks whether the list includes a
name of the item's recorded subjects. The reference for both uses is
reassigned names: names exchanged within their mathematical area for the
search, and another item's list for the description. The plain
alternative for both is a word count, matched as for the literal word
above: for the search, the items that contain the word come first, and
for the description, the names are ranked by their TF-IDF weights in the
item's text, with ties broken at random in both. Intervals for the
description come from the 9,999 draws of the template families.
Classification into the six content groups, a use that does not need the
names, places each item by the nearest group centroid with its whole
template family held out, for the raw embedding, the scores, TF-IDF of
the item text and the directions without names, beside profiles built
from each group's 30 characteristic keywords (Part D).

\subsection{Planned and Exploratory
Analyses}\label{planned-and-exploratory-analyses}

The study was not preregistered. The same item bank informed the design
and evaluates it, through the choice of the embedding model, the form of
the scores, FC's tasks, DK's reported checkpoint, the aggregation of the
content groups and the adoption of the exploratory factor analysis, so
no result is an independent test, and the results may overstate
performance on new items. Two contrasts were fixed before their results
were read, FC's raw-embedding gain over QW as the mean over its seeds
and DK's gain in the scores at epoch 5 (Part C); the other comparisons
between models are descriptive. The centered unwhitened scores were
adopted as the primary form after they predicted better than uncentered
scores, and before recognition under the other forms was computed. The
reassignment references, the fixed example, the written-division
criterion, whose rule was set after the ten items with the highest
\emph{division} scores had been read, the matched keyword sets, the
restriction and removal fits, recognition under the forms, the partial
correlations, the directions without names, the two uses and the
classification with families held out were added after the other results
were known and are exploratory. The analyses ran in Python (Python
Software Foundation, 2025) and R (R Core Team, 2025); Part F lists every
package and gives the REFORMS checklist (Kapoor et al., 2024).

\subsection{Transparency and Openness}\label{transparency-and-openness}

The available item pool fixed the sample size, and the sections above
report how the items, learners and pairs of items were selected, every
exclusion and every measure. Neither the design nor the analyses were
preregistered; the previous section separates the contrasts fixed in
advance from the exploratory analyses.

{A public Zenodo record,
\href{https://doi.org/10.5281/zenodo.24412148}{https://doi.org/10.5281/zenodo.24412148},
holds} the analysis code; each reported model's stored export, which
holds the items' embedding vectors, FC's being averaged from its three
seeds' deposited exports by a deposited step; the out-of-fold
predictions; the factor fits; the reports behind the reported numbers;
the keyword list with the sources' retrieval records and licenses; and a
text-free item file with the content groups' item labels. It holds no
source passages, source snapshots or trained adapters: OpenStax asks
permission before its books are used to train language models, Oak
restricts some lessons, and the adapted models trained on such passages.
From the stored exports, readers can repeat the scoring, the prediction
and the psychometric analyses; the analyses that read the item texts or
Eedi's metadata, and rebuilding the representations, need inputs the
record omits, so the representations can be reconstructed only
approximately from the sources as they are served today (Supplemental
Material, Part F). An item framework built in earlier work with AI
assistance guided FC's choice of tasks (Part C); its item assignments
are deposited and its original prompts were not retained. The responses
come from Eedi's public release for the NeurIPS 2020 Education Challenge
(Wang et al., 2020), licensed under CC BY-NC-ND 4.0 with a further
restriction on the question images; the manuscript points to that
release rather than redistributing it, and neither the images nor the
item texts transcribed from them are shared. The study's own files are
licensed under CC BY-NC 4.0, the terms of Eedi's data and of each source
continuing to apply to what is computed from them, and the record's
README gives the commands and the third-party resource disclosure table,
which states the source, terms and access route of each external
resource.

The research meets all ethical guidelines, including adherence to the
legal requirements of the study country. Only previously collected,
de-identified response data released for the NeurIPS 2020 Education
Challenge (Wang et al., 2020) were analyzed, with no new data collected
and no participant contact, and the external corpora were used under
their licenses (Supplemental Material, Part A).

\subsection{Use of Generative AI}\label{use-of-generative-ai}

The open-weight embedding model Qwen3-Embedding-8B and the models
adapted from it are research instruments of the study; their training
and evaluation are described above, and their stored representations are
deposited as stated above. The item texts are AI-assisted transcriptions
from earlier work, checked manually against the original images (S.-T.
Chen \& Chen, 2026). The content groups and finest subjects come from
Eedi's own tags, and no model assigned an item label. An earlier item
framework, built in earlier work with AI assistance, guided the study's
development; it enters none of the reported analyses, and its skill
families and merged groups enter only the account of FC's choice of
tasks in the Supplemental Material (Part C). During the preparation of
this work, the author used the AI assistants OpenAI's Codex (OpenAI,
2026) and Anthropic's Claude (Anthropic, 2026) to assist with literature
review, analysis code, and text drafting and editing. The author
prepared, revised, finalized, and verified all content and takes full
responsibility for it.

\section{Results}\label{results}

\subsection{Foundation}\label{foundation}

Table~\ref{tbl-foundation} gives the evidence for the joint
representation. QW's raw embedding predicted 1PL difficulty at an
out-of-fold \emph{R}\textsuperscript{2} of .584, its projection onto the
keyword span at .579 and the centered unwhitened scores at .550, .034
{[}.008, .063{]} below the raw embedding, whereas the TF-IDF baseline
reached .360. The steps of .005 from the raw embedding to the span and
.029 from the span to the scores compare fitted models, each
standardized and tuned on its own, so they describe how close the scores
come to the raw embedding rather than divide the loss between the span
and the weighting of its directions. No equivalence margin was set
before the comparison, so the scores are not called equivalent to the
raw embedding, and their retention of 94\% of its
\emph{R}\textsuperscript{2} supports a use that rests on prediction only
as far as the use tolerates that loss.

The scores reproduced closely across random halves of the full corpus:
the median split-half correlation over keywords was .977 for QW's
primary scores, .978 for FC and .984 for DK. Reproducibility varied by
keyword, however. Of QW's 3,253 keywords, 593 averaged below .90, almost
all of them with fewer than 100 reference documents (Part B), so a
decision checks the reliability of the coordinates that it uses.
Adaptation on external text raised prediction: FC's raw embedding gained
+.090 {[}+.056, +.127{]} over QW's, equal in substance to the contrast
fixed in advance, the mean over its seeds (+.088 {[}+.054, +.123{]}),
and DK's scores at epoch 3 gained +.061 {[}+.015, +.111{]}, whereas its
contrast fixed in advance, at epoch 5, was +.045 {[}−.003, +.096{]}
(Part C). FC's tasks were chosen to answer results on these items, so
part of its gain may reflect familiarity with the bank.

Directions without names kept the prediction as well. The keyword bank
turned at random, which keeps its spectrum, predicted difficulty at .554
on average (.525 to .594 over ten rotations) against .550 for the named
scores, a difference whose 95\% interval, {[}−.019, +.029{]}, includes
zero, and 3,253 directions drawn at random predicted at .577 (.561 to
.588), with the raw embedding at .584. The orientation of a bank
matters, since rotations differ by up to .07, but the named orientation
predicted no better than a random one, and the directions drawn at
random predicted a little better, all ten draws above the named scores
and four with intervals above zero, consistent with their flatter
spectrum, as for the half-whitened scores (.574; Part B). Neither
control measures a cost of naming. Substantial predictive information is
thus retained without meaningful keyword directions, so prediction and
retention establish the representation, not the names.

\Needspace*{3.6in}

\begingroup\small

{

\begin{longtable}[]{@{}
  >{\raggedright\arraybackslash}p{(\linewidth - 6\tabcolsep) * \real{0.3700}}
  >{\raggedleft\arraybackslash}p{(\linewidth - 6\tabcolsep) * \real{0.2100}}
  >{\raggedleft\arraybackslash}p{(\linewidth - 6\tabcolsep) * \real{0.2100}}
  >{\raggedleft\arraybackslash}p{(\linewidth - 6\tabcolsep) * \real{0.2100}}@{}}

\caption{\label{tbl-foundation}Prediction of Difficulty and
Reproducibility of the Scores}

\tabularnewline

\toprule\noalign{}
\begin{minipage}[b]{\linewidth}\raggedright
Representation
\end{minipage} & \begin{minipage}[b]{\linewidth}\raggedleft
QW
\end{minipage} & \begin{minipage}[b]{\linewidth}\raggedleft
FC
\end{minipage} & \begin{minipage}[b]{\linewidth}\raggedleft
DK
\end{minipage} \\
\midrule\noalign{}
\endhead
\bottomrule\noalign{}
\endlastfoot
Raw embedding, \emph{R}\textsuperscript{2} & .584 & .674 & .643 \\
~~~Gain over QW {[}95\% CI{]} & & +.090 {[}+.056, +.127{]} & +.059
{[}+.019, +.099{]} \\
Raw embedding projected onto the keyword span,
\emph{R}\textsuperscript{2} & .579 & & \\
Contextual scores, \emph{R}\textsuperscript{2} & .550 & .590 & .611 \\
~~~Minus the model's raw embedding {[}95\% CI{]} & −.034 {[}−.063,
−.008{]} & −.084 {[}−.119, −.055{]} & −.032 {[}−.063, −.003{]} \\
~~~Gain over QW {[}95\% CI{]} & & +.040 {[}−.012, +.096{]} & +.061
{[}+.015, +.111{]} \\
Split-half reliability of the scores, median over keywords & .977 & .978
& .984 \\
TF-IDF of the item text, \emph{R}\textsuperscript{2} & .360 & & \\

\end{longtable}

}

\endgroup
\begin{apanote}

\emph{Note.} Out-of-fold prediction of 1PL difficulty for the 337 items,
as the mean over 100 ten-fold assignments, with paired 95\%
item-bootstrap intervals. Contextual scores are centered and unwhitened.
FC is the model averaged from its three seeds, and DK is at epoch 3, a
checkpoint preferred after evaluation; the two contrasts fixed in
advance are given in the text. Split-half reliability is the correlation
across items between a keyword's scores from banks estimated on random
halves of the reference corpus, averaged over ten splits, as a median
over keywords. TF-IDF = term frequency--inverse document frequency.

\end{apanote}

\subsection{Interpretation}\label{interpretation}

\subsubsection{The Same 42 Coordinates Across Content, Responses and
Prediction}\label{the-same-42-coordinates-across-content-responses-and-prediction}

Table~\ref{tbl-matched} follows the 42 subject-name scores across three
criteria, against 99 sets of 42 other keywords matched on area and
document frequency. On content, the names' mean AUC over the 26 targets
was .800, against a median of .516 for the matched sets, and no set
reached it. On responses, the similarity of items' profiles on the 42
names correlated with \emph{Q}\textsubscript{3} at .167, .169 and .134
under the 1PL, 2PL and two-factor 2PL residuals, against medians of
.132, .139 and .108, and again no set reached it. On prediction,
however, the 42 names fitted alone reached an out-of-fold
\emph{R}\textsuperscript{2} of .206, against a median of .191, and 32 of
the 99 sets did as well or better. The 42 were chosen because they
appear in the platform's subject names, not because they passed a test.

\Needspace*{4.0in}

{

\begin{longtable}[]{@{}
  >{\raggedright\arraybackslash}p{(\linewidth - 10\tabcolsep) * \real{0.3000}}
  >{\raggedright\arraybackslash}p{(\linewidth - 10\tabcolsep) * \real{0.1500}}
  >{\raggedleft\arraybackslash}p{(\linewidth - 10\tabcolsep) * \real{0.1200}}
  >{\raggedleft\arraybackslash}p{(\linewidth - 10\tabcolsep) * \real{0.1100}}
  >{\raggedleft\arraybackslash}p{(\linewidth - 10\tabcolsep) * \real{0.1800}}
  >{\raggedleft\arraybackslash}p{(\linewidth - 10\tabcolsep) * \real{0.1400}}@{}}

\caption{\label{tbl-matched}The 42 Subject-Name Scores Against 99
Matched Keyword Sets}

\tabularnewline

\toprule\noalign{}
\begin{minipage}[b]{\linewidth}\raggedright
Criterion
\end{minipage} & \begin{minipage}[b]{\linewidth}\raggedright
Object
\end{minipage} & \begin{minipage}[b]{\linewidth}\raggedleft
The 42 names
\end{minipage} & \begin{minipage}[b]{\linewidth}\raggedleft
Matched sets, median
\end{minipage} & \begin{minipage}[b]{\linewidth}\raggedleft
Matched sets, 2.5th to 97.5th percentile
\end{minipage} & \begin{minipage}[b]{\linewidth}\raggedleft
Sets as high or higher
\end{minipage} \\
\midrule\noalign{}
\endhead
\bottomrule\noalign{}
\endlastfoot
Content AUC, mean over the 26 targets & Individual coordinate & .800 &
.516 & .470 to .572 & 0 \\
Profile similarity with \emph{Q}\textsubscript{3}, 1PL residuals & Item
structure & .167 & .132 & .116 to .153 & 0 \\
Profile similarity with \emph{Q}\textsubscript{3}, 2PL residuals & Item
structure & .169 & .139 & .126 to .158 & 0 \\
Profile similarity with \emph{Q}\textsubscript{3}, two-factor 2PL
residuals & Item structure & .134 & .108 & .093 to .123 & 0 \\
Out-of-fold \emph{R}\textsuperscript{2} for \emph{b}, the 42 scores
alone & Joint representation & .206 & .191 & .121 to .268 & 32 \\
Change in \emph{R}\textsuperscript{2} when the full model is refitted
without the 42 & Joint representation & −.00005 & & & \\

\end{longtable}

}

\begin{apanote}

\emph{Note.} QW's centered unwhitened scores of the 337 items. Each of
the 99 matched sets replaces every name by a keyword of the same
mathematical area and document-count band, drawn without replacement
within the set. Content AUC is the area under the curve of each keyword
for its name's target items, averaged over the 26 distinct target sets.
Profile similarity is the correlation of two items' profiles on the 42
keywords, correlated with \emph{Q}\textsubscript{3} over the 2,510 pairs
with identical finest subjects from different template families, both
expressed as deviations from their subject's mean.
\emph{R}\textsuperscript{2} is the mean out-of-fold value over 100
ten-fold assignments; the full model on all 3,253 scores reaches .550,
and the 95\% interval for its change without the 42, from 2,000 paired
item bootstraps, is {[}−.0008, +.0007{]}. The matched sets are no
reference for this change. Counts of sets as high as the names are
descriptive. \emph{b} = 1PL difficulty.

\end{apanote}

The matched sets are the reference for the fit of the 42 alone, which
reached about 37\% of the full model's \emph{R}\textsuperscript{2} of
.550 from 1.3\% of the coordinates, an appreciable but ordinary
prediction. Refitting the full model without the 42 asks a different
question. It changed \emph{R}\textsuperscript{2} by −.00005 {[}−.0008,
+.0007{]}, so the other 3,211 coordinates can replace the 42; a refit
cannot show that the original model makes no use of them, and the
supplement reports how the fitted model's predictions move when the 42
are set to their means (Part D).

\subsubsection{The Names}\label{the-names}

\begin{figure}[p]

\caption{\label{fig-names}Keywords Named by Eedi's Subjects}

\centering{

\pandocbounded{\includegraphics[keepaspectratio]{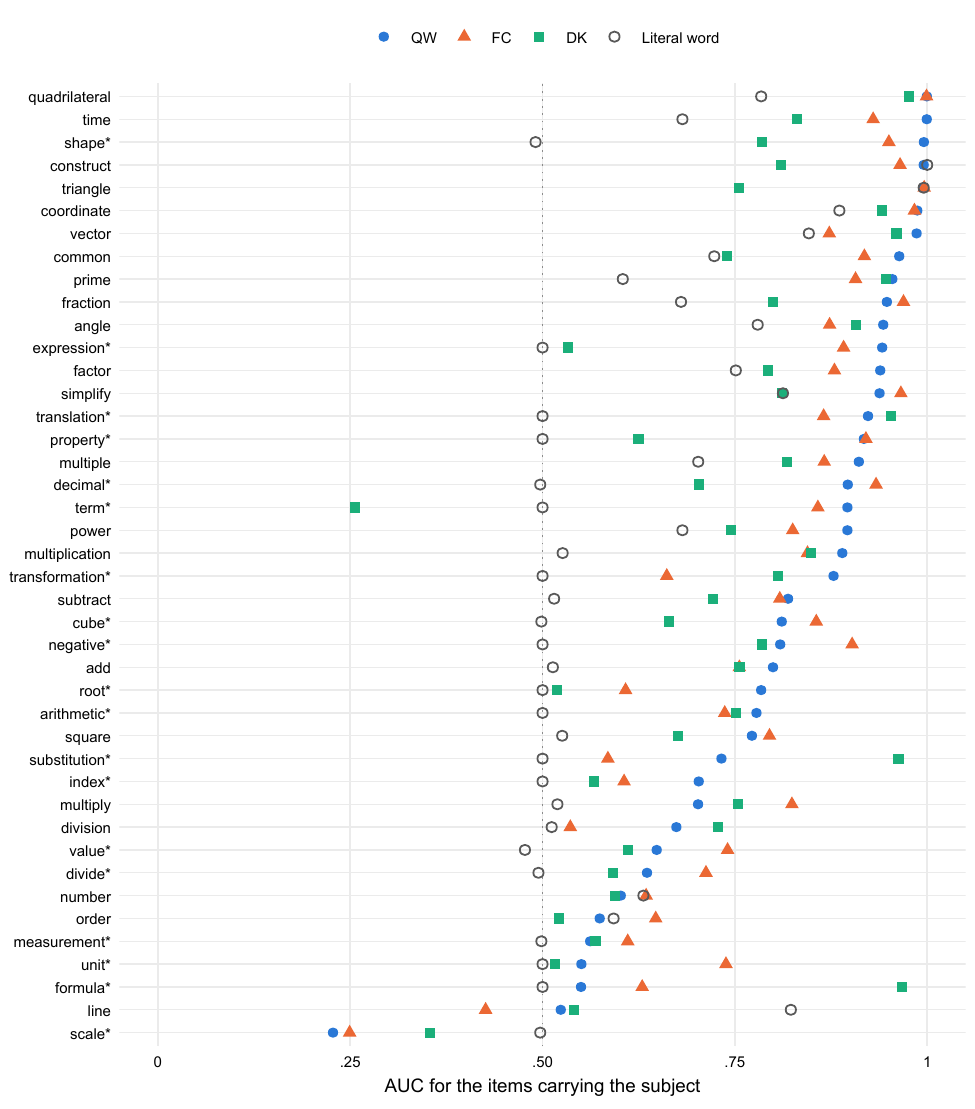}}

\begin{apanote}

\emph{Note.} Area under the curve (AUC) of each keyword that names an
official topic or finest subject, for the items carrying that subject
against all other items. Filled marks: the keyword's contextual scores
in each model; open circles: literal occurrence of the word in the item.
An asterisk marks a word that appears in none of its target items. The
dotted line is chance. FC is the model averaged from its three seeds,
and DK is at epoch 3.

\end{apanote}

}

\end{figure}

Figure~\ref{fig-names} checks the named coordinates against the items
that Eedi's subject names describe. Across the 42 keywords, the median
AUC on QW was .884, against .514 for the word's literal occurrence, and
.830 across the 38 keywords that can be judged on the items lacking the
word; the named coordinate ranked at a median of 32.5 among the 3,253
keywords for its own items. Averaged over the 26 distinct target sets,
the names' AUC was .800, against .553 expected if each name were
reassigned among the names of its mathematical area. Within the parent
topics, where a score must separate a finest subject from its neighbors,
17 comparisons over 13 distinct local targets gave a mean AUC of .722,
against .495 expected under reassignment within the topic. The names
thus carried information specific to their items, beyond what the names
of the same area or topic carry.

The comparison items change the answer, and so does the criterion. For
the 33 items filed under Mental Multiplication and Division, the AUC of
\emph{division} fell from .714 {[}.627, .794{]} against the 274 items
outside Basic Arithmetic to .308 {[}.113, .509{]} against the other 30
items inside it, a paired change of −.406 {[}−.608, −.189{]}; the
interval for the second value alone includes .50, so the paired change
carries the evidence. On the same comparison inside the topic,
\emph{multiplication} reached .765 {[}.600, .889{]}, .457 {[}.281,
.648{]} above \emph{division}. The low value for \emph{division} comes
largely from the filing: only 5 of the 33 items contain a written
division, against 13 of the topic's other 30. Judged against the written
divisions, the AUC of the same score on the same 63 items rose from .308
to .886 {[}.757, .972{]}, a paired change of .578 {[}.362, .780{]}. It
was .868 {[}.723, .964{]} when only items of the same finest subject
were compared, whereas \emph{multiplication} reached .359 {[}.190,
.532{]} inside the topic and .381 {[}.165, .618{]} within a finest
subject. Only the distinction that the criterion draws has changed
between the two tests. The second criterion marks notation, so it
supports \emph{division} as the name of a score that finds items showing
a division, and it leaves open which operation an item requires
(template-family intervals; the example and the rule were chosen after
inspection; Part D).

Specificity also differs from accuracy: \emph{translation} reached .923
although the word appears in none of its 13 items, yet it ranked 369th
of the 3,253 keywords for them, whereas \emph{multiplication} ranked
first. The scores read notation as well as vocabulary. None of the 58
negative-number items uses the word \emph{negative}, whose score reached
.809, but a minus sign before a digit ranked the same items at .859 to
.893, depending on the rule (Part D). Six keywords stayed below .60, and
the criterion explains some of these failures but not all: \emph{scale}
(.228) was judged against six items filed under constructing triangles
and angles, a coarse criterion, whereas \emph{formula} (.550) failed
against the specific finest subject Substitution into Formula. Finally,
25 of the 42 names share their target with at least one other name, such
as \emph{add} and \emph{subtract} or \emph{vector} and
\emph{translation}, and for these names the content test cannot tell
which name is correct (Part D).

\subsubsection{Groups Described by Their
Keywords}\label{groups-described-by-their-keywords}

Table~\ref{tbl-groups} gives each content group's characteristic
keywords on QW, chosen by group contrast without reference to
difficulty, and they name the group's content: terms of number theory
for Factors, multiples, powers and roots; operations, their laws and
brackets for Arithmetic and decimals; signs, deficits and subtraction
for Negative numbers; fraction words for Fractions; coordinate words for
Algebra, from its nine Co-ordinates items; and shape, angle and movement
words for Geometry and measure. Some words remain hard to interpret,
such as \emph{probable}, \emph{turtle} and \emph{sail}. A keyword's
group contrast, its contribution to one item's group profile, its
correlation with difficulty and its coefficient in a fitted model are
four different quantities; correlations of single keywords with
difficulty, 93 of them beyond a Bonferroni cutoff, read individual
coordinates against a criterion that cannot check their names, and they
serve only as candidate features for expert review (Part D).

\Needspace*{3.3in}

{

\begin{longtable}[]{@{}
  >{\raggedright\arraybackslash}p{(\linewidth - 2\tabcolsep) * \real{0.2353}}
  >{\raggedright\arraybackslash}p{(\linewidth - 2\tabcolsep) * \real{0.7647}}@{}}

\caption{\label{tbl-groups}QW's Group Keywords}

\tabularnewline

\toprule\noalign{}
\begin{minipage}[b]{\linewidth}\raggedright
Group (items)
\end{minipage} & \begin{minipage}[b]{\linewidth}\raggedright
Ten keywords with the highest group contrast \emph{t}, in order, with
\emph{t}
\end{minipage} \\
\midrule\noalign{}
\endhead
\bottomrule\noalign{}
\endlastfoot
Factors, multiples, powers and roots (91) & prime .071, common .062, lcm
.057, factor .048, hcf .046, composite .044, gcf .041, probable .039,
lcd .039, denominator .038 \\
Arithmetic and decimals (67) & multiplication .041, bracket .040,
associative .034, mental .034, addition .033, redistribution .032,
parenthesis .031, subtraction .030, mentally .030, rewrite .028 \\
Negative numbers (58) & nonnegative .070, subtraction .058, deficit
.049, sign .047, self .042, n .041, x .041, subtract .040, celsius .040,
negative .040 \\
Fractions (50) & improper .070, proper .055, fraction .054, halve .050,
thousandth .048, bisect .043, / .038, hundredth .037, twentieth .036,
sector .034 \\
Algebra (24) & coordinate .034, midpoint .032, locate .031, cartesian
.031, plot .029, substitute .028, midway .027, equation .027, inequality
.027, let .026 \\
Geometry and measure (47) & rectilinear .049, turtle .048, acute .046,
sail .045, right .043, rotate .042, rectangular .041, spherical .041,
translation .041, slant .039 \\

\end{longtable}

}

\begin{apanote}

\emph{Note.} \emph{t} is the group contrast defined in the Method, on
QW's contextual scores; item counts are in parentheses.

\end{apanote}

\subsubsection{What Reweighting and Training
Do}\label{what-reweighting-and-training-do}

Table~\ref{tbl-forms} sets the three centered forms of each model's
scores side by side, and it shows that one change of representation
moved the kinds of evidence in different directions. For QW, whitening
raised prediction (.550, .574 and .588 from unwhitened to fully
whitened) while lowering reproducibility (.977, .951 and .893) and
fidelity (1, .877 and .625), and recognition peaked at half-whitening.
Half-whitening improved prediction and every recognition measure,
whereas full whitening lowered the mean over the 26 targets slightly
(.793 against .800) and moved single coordinates: on the same five
items, \emph{formula} fell from .550 to .059 and \emph{substitution}
rose from .733 to .892, because a whitened coordinate contrasts its
keyword with its neighbors. Large changes in fidelity thus coexisted
with preserved or improved recognition in aggregate, while individual
coordinates moved. The ordinary forms, from the bank without document
centering, show the same divergence more sharply (Parts B and D).
Half-whitened, they recognized the names best of QW's six forms, with a
median AUC of .936, a mean of .854 over the 26 targets and .808 within
topics, and predicted as the primary form did (.551 against .550), at a
fidelity of .759. The centered unwhitened scores nevertheless stay the
primary form, which was fixed before recognition under the other forms
was computed, and no form is selected from this comparison.

Better prediction after training did not bring better recognition
consistently. DK, which predicted best from the scores, fell below QW
unwhitened (.734 against .800 over the targets, and lower on 34 of the
42 keywords), was level with it half-whitened on the mean over the
targets (.821 against .815) and stayed below it on the median and within
topics in both forms. These differences in AUC carry no intervals. The
names of an adapted model thus depend on the reweighting as well as on
the training, and a comparison of models on their names states the form
of the scores.

\Needspace*{4.2in}

\begingroup\small

{

\begin{longtable}[]{@{}
  >{\raggedright\arraybackslash}p{(\linewidth - 14\tabcolsep) * \real{0.0800}}
  >{\raggedright\arraybackslash}p{(\linewidth - 14\tabcolsep) * \real{0.2400}}
  >{\raggedleft\arraybackslash}p{(\linewidth - 14\tabcolsep) * \real{0.1000}}
  >{\raggedleft\arraybackslash}p{(\linewidth - 14\tabcolsep) * \real{0.1100}}
  >{\raggedleft\arraybackslash}p{(\linewidth - 14\tabcolsep) * \real{0.1000}}
  >{\raggedleft\arraybackslash}p{(\linewidth - 14\tabcolsep) * \real{0.1000}}
  >{\raggedleft\arraybackslash}p{(\linewidth - 14\tabcolsep) * \real{0.1300}}
  >{\raggedleft\arraybackslash}p{(\linewidth - 14\tabcolsep) * \real{0.1400}}@{}}

\caption{\label{tbl-forms}Prediction, Reproducibility and Recognition
Under Three Forms of the Scores}

\tabularnewline

\toprule\noalign{}
\begin{minipage}[b]{\linewidth}\raggedright
Model
\end{minipage} & \begin{minipage}[b]{\linewidth}\raggedright
Form
\end{minipage} & \begin{minipage}[b]{\linewidth}\raggedleft
\emph{R}\textsuperscript{2} for \emph{b}
\end{minipage} & \begin{minipage}[b]{\linewidth}\raggedleft
Split-half reliability
\end{minipage} & \begin{minipage}[b]{\linewidth}\raggedleft
Score fidelity
\end{minipage} & \begin{minipage}[b]{\linewidth}\raggedleft
Median AUC
\end{minipage} & \begin{minipage}[b]{\linewidth}\raggedleft
Mean AUC over the 26 targets
\end{minipage} & \begin{minipage}[b]{\linewidth}\raggedleft
Within-topic AUC
\end{minipage} \\
\midrule\noalign{}
\endhead
\bottomrule\noalign{}
\endlastfoot
QW & Unwhitened (primary) & .550 & .977 & 1 & .884 & .800 & .722 \\
& Half-whitened & .574 & .951 & .877 & .913 & .815 & .766 \\
& Fully whitened & .588 & .893 & .625 & .892 & .793 & .766 \\
FC & Unwhitened & .590 & .978 & 1 & .850 & .786 & .690 \\
& Half-whitened & .627 & .946 & .840 & .894 & .811 & .750 \\
& Fully whitened & .660 & .877 & .544 & .848 & .790 & .736 \\
DK & Unwhitened & .611 & .984 & 1 & .753 & .734 & .618 \\
& Half-whitened & .638 & .946 & .815 & .839 & .821 & .707 \\
& Fully whitened & .646 & .854 & .443 & .826 & .801 & .728 \\

\end{longtable}

}

\endgroup
\begin{apanote}

\emph{Note.} Centered contextual scores of the 337 items under the three
whitening forms. \emph{R}\textsuperscript{2} is the mean out-of-fold
value over 100 ten-fold assignments; relative to QW's unwhitened scores,
half-whitening adds .025 {[}.011, .040{]} and full whitening .038
{[}.014, .066{]}, with 95\% item-bootstrap intervals. Split-half
reliability and score fidelity are medians over the 3,253 keywords;
fidelity is the correlation across items between a keyword's score in
the form and its unwhitened score. The three AUC columns concern the 42
subject-name keywords: their median, their mean over the 26 distinct
target sets, and their mean within the parent topics over 13 distinct
local targets. Expected values if names were reassigned are .553 over
the bank and .495 within topics for QW's primary form, and .533 to .557
and .474 to .511 across the nine rows. FC is the model averaged from its
three seeds, and DK is at epoch 3. \emph{b} = 1PL difficulty.

\end{apanote}

\subsubsection{Groupings and Responses}\label{groupings-and-responses}

The exploratory factor analysis gave 12 factors for QW and 10 for DK,
whose groupings corresponded partly but well above chance to the six
content groups (ARI = .341 and .182, against permutation 95th
percentiles of .007 and .010), whereas FC's two factors left every item
on the same strongest factor (Part D). With the number of factors held
at 12, random halves of the reference corpus reproduced QW's factors
closely (minimum congruence .983); whether the halves would retain the
same number of factors was not tested. For instance, the grouping named
by \emph{lcm}, \emph{prime} and \emph{hcf} gathers all 49 of its items
from Factors, multiples, powers and roots, and the grouping named by
\emph{prove}, \emph{theorem} and \emph{whilst} draws 22 of its 31 items
from the same group. Whether the second describes proof or the wording
that its items share is the part of a grouping that the response
evidence cannot check, since the evidence would be the same under any
name.

\begin{figure}[tb]

\caption{\label{fig-q3}Residual Association Within QW's and DK's
Groupings Inside Eedi's Finest Subjects}

\centering{

\pandocbounded{\includegraphics[keepaspectratio]{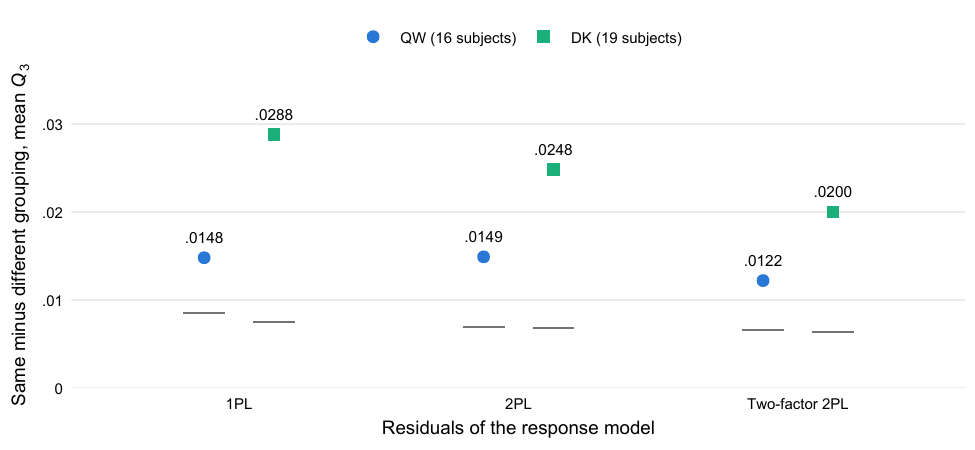}}

\begin{apanote}

\emph{Note.} Pairs of items with identical finest subjects from
different template families; the contrast is computed in each subject
that has pairs in the same and in different groupings and averaged with
weights proportional to the subject's pairs. Each point is a model's
contrast, and the grey bar beside it is the 95th percentile of 9,999
shuffles of items within subjects, under the same response model. The
two models contribute different informative subjects and are not ranked.
FC's items all share one grouping, so it has no contrast. DK is at epoch
3.

\end{apanote}

}

\end{figure}

Figure~\ref{fig-q3} gives the response evidence within the platform's
finest subjects, with pairs from one template family left out. Items in
the same QW grouping showed more residual association than items in
different groupings, by .0148, .0149 and .0122 in mean
\emph{Q}\textsubscript{3} under the 1PL, 2PL and two-factor 2PL, each
above its shuffle 95th percentile (.0085, .0069 and .0066), over 16
informative subjects; DK's contrasts were .0288, .0248 and .0200,
against .0075, .0068 and .0064, over 19. Because the informative
subjects differ, each model is read against its own reference and the
two are not ranked. Over all pairs, Eedi's finest subjects exceed QW's
groupings (.0392, .0315 and .0244 against .0229, .0200 and .0136 under
the three response models; Part D), so the within-subject contrast
answers the incremental question of whether the groupings carry residual
association beyond the platform's finest classification.

Within finest subjects, the similarity of two items' score profiles
correlated with their \emph{Q}\textsubscript{3} at .169 {[}.096,
.233{]}, against .206 for raw-embedding similarity and .167 for TF-IDF
similarity of the item texts. Given raw-embedding similarity, the
partial correlation of profile similarity with \emph{Q}\textsubscript{3}
was .001, .007 and .010 under the three response models for all scores,
and .019, .030 and .035 for the 42 names, so the scores add little
linear association beyond raw-embedding similarity. The association is
retrospective: the groupings carry residual association, whereas whether
text anticipates LD remains to be tested.

\subsection{Application}\label{application}

Table~\ref{tbl-uses} evaluates two uses that rely on the names, each at
the cutoff that a user inspects. Searching the bank by name placed on
average 5.02 items of the target among the first ten, against 1.31 if
the names were reassigned within their area and 3.29 when the items
containing the word came first. Describing one item by its three highest
of the 42 declared names gave at least one name of its recorded subjects
for .816 of the items, against .199 for another item's list and .568 for
the names' TF-IDF weights in the item's text.

\Needspace*{2.6in}

{

\begin{longtable}[]{@{}
  >{\raggedright\arraybackslash}p{(\linewidth - 8\tabcolsep) * \real{0.2200}}
  >{\raggedright\arraybackslash}p{(\linewidth - 8\tabcolsep) * \real{0.3600}}
  >{\raggedleft\arraybackslash}p{(\linewidth - 8\tabcolsep) * \real{0.1400}}
  >{\raggedleft\arraybackslash}p{(\linewidth - 8\tabcolsep) * \real{0.1400}}
  >{\raggedleft\arraybackslash}p{(\linewidth - 8\tabcolsep) * \real{0.1400}}@{}}

\caption{\label{tbl-uses}Two Uses of the Named Scores}

\tabularnewline

\toprule\noalign{}
\begin{minipage}[b]{\linewidth}\raggedright
Use
\end{minipage} & \begin{minipage}[b]{\linewidth}\raggedright
Statistic
\end{minipage} & \begin{minipage}[b]{\linewidth}\raggedleft
Named scores
\end{minipage} & \begin{minipage}[b]{\linewidth}\raggedleft
Reassigned names
\end{minipage} & \begin{minipage}[b]{\linewidth}\raggedleft
Word counts
\end{minipage} \\
\midrule\noalign{}
\endhead
\bottomrule\noalign{}
\endlastfoot
Search a bank by name & Target items among the first ten, mean over the
26 targets & 5.02 & 1.31 & 3.29 \\
Describe one item from 42 declared names & Share of items with a name of
their recorded subjects among their three highest names & .816 & .199 &
.568 \\

\end{longtable}

}

\begin{apanote}

\emph{Note.} QW's centered unwhitened scores of the 337 items. Search:
the items with the ten highest scores on each of the 42 names, counted
against the name's target items; names sharing a target are averaged
first, and ten items drawn at random give .82. Reassigned names: for the
search, each name exchanged with the names of its mathematical area,
itself included; for the description, another item's list. Word counts:
for the search, items containing the word ranked first; for the
description, the names' TF-IDF weights in the item's text; ties broken
at random in both. For the description, each score is standardized
across the items, and the scores exceed word counts by .248 {[}.183,
.315{]} (95\% interval from 9,999 bootstrap draws of the 243 template
families).

\end{apanote}

\emph{What a list shows.} A search is judged at the cutoff that the user
inspects, against a criterion that draws the distinction the user needs.
On the cutoff, \emph{decimal} has an AUC of .897 but none of its 6 items
among its first ten, so an AUC over all pairs can say little about the
top of a list, whereas \emph{translation} finds 10 of 10 although none
of its 13 items contains the word. On the criterion, \emph{division}
finds 1 of its 33 filed items among its first ten, close to the .98
expected from ten random choices, yet 7 of the ten contain a written
division, against 1.10 expected, and 6 of the 7 are filed under other
subjects. The filing would call this search a failure, whereas a user
who wants items that show a division would keep most of the list.

\emph{Standardizing the scores.} Standardizing each of the 42 scores
across items left every search unchanged and raised the description from
.721 to .816, as the fourth transformation of the Framework implies.
This is the reason why both directions of use are tested.

\emph{What the names add to words.} For describing an item, the scores
exceeded word counts by .248 {[}.183, .315{]} at three names and by .092
{[}.005, .180{]} at one. At one name the gain came from the 133 items
whose text holds none of the 42 names, where the scores fitted .489 of
the items against .067 by chance, whereas for the other 204 items word
counts did better (.725 against .603). The two sources are
complementary.

\emph{Why a small declared vocabulary.} With all 3,253 keywords
competing, the highest one fitted the recorded subject for .050 of the
items, and the first ten included a fitting name for .288 against .039
for another item's list. Only the 42 names can be credited, so other apt
keywords count as misses. The advice is to estimate many coordinates,
declare the vocabulary that a decision needs and test it.

\emph{Limits.} Classification does not need the names and does not favor
the scores. With whole template families held out, nearest-centroid
placement into the six content groups was right for .887 of the items
from the raw embedding and .849 from TF-IDF, against .718 from the
scores and .748 from their 30-keyword profiles, whereas the same two
rules reached .882 and .857 from 3,253 directions drawn at random and
.801 and .807 from the keyword bank turned at random, which keeps its
spectrum (Part D). Embedding the search phrase directly also ranks items
better than the scores do (mean AUC .940 against .896 over 11 subjects,
in the deposited analysis of curriculum terms; Part D), so the case for
named scores rests on a fixed set of variables that can be tested and
analyzed, not on search accuracy. Finally, the scores of the 42 names do
not explain difficulty better than other keywords do
(Table~\ref{tbl-matched}).

\section{Discussion}\label{discussion}

This study asked how researchers can establish what named embedding
scores measure and which uses that evidence supports. The answer is an
order of work that follows from one principle: evidence that stays the
same when two interpretations are exchanged cannot distinguish them.
First, establish the representation. Prediction of item parameters and
reproducibility across reference documents show that the scores carry
the embedding's information and can be rebuilt, but they would hold
under any names, and on this bank directions without names kept the
prediction as well. Second, test the names against reassigned names and
against the alternatives that a researcher must tell apart. Here the 42
subject-name scores distinguished their designated items and tracked
residual response associations more strongly than all 99 matched sets of
other keywords, although their prediction of difficulty was ordinary
among those sets and the other coordinates could replace them. Third,
use a declared and tested vocabulary for a stated decision, and evaluate
it at the cutoff that the user inspects. Searching by name and
describing an item from 42 declared names exceeded reassigned names and
word counts, whereas classification into content groups, which does not
need the names, was better served by the raw embedding or a word count.

At each step, researchers should report the reference value against
which the evidence is judged. For the representation, it is the raw
embedding, a lexical baseline and directions without names, with the
loss stated with its interval and, where a use rests on prediction, a
tolerance fixed before the comparison, together with the reproducibility
of the coordinates that a decision uses. For a name, it is the AUC
expected under reassigned names, the comparison items, the names that
share the criterion's target and the distinctions that the criterion
draws, since among the neighboring items of one topic the same
\emph{division} score fell to .308 against the platform's filing and
reached .886 against the written divisions. For a use, it is reassigned
names and the plain alternative for the same task, in the direction in
which the use is made, since standardizing the scores left every search
unchanged and changed the descriptions. The same scores should be
followed across content, prediction and responses, as in
Table~\ref{tbl-matched}, and a whitened or adapted model should be
reported on recognition as well as on prediction: reweighting the bank
by half-whitening improved prediction and every recognition measure
while moving individual coordinates substantially, and adaptation
improved prediction without improving recognition consistently.

Named scores also invite comparisons of materials, such as two
assessments, two versions of a questionnaire or texts from different
times. Such a comparison holds the encoder, the keyword bank, the form
of the scores and the reference values fixed, and compares mean scores
within comparable blueprint cells, averaged with common weights.
Standardizing each set separately would set both means to zero, and a
constant offset in one set can leave its AUCs unchanged while shifting
its mean, so the reference values must be shared. Uses in other domains,
such as describing questionnaires, interventions and textbooks or
following the content of materials over time, follow the same order of
work and are to be evaluated there.

In practice, one may use named scores to describe a bank's content in
named terms at the level that its comparisons support, for example to
retrieve the items of a finest subject or those that show a division,
but not to state which operation an item requires, for which this study
had no criterion. Profile similarity can nominate item pairs for review
of LD once its value is tested prospectively, since the evidence here is
retrospective and the scores add little linear association beyond
raw-embedding similarity. Prediction at the level observed cannot
replace calibration, and its value as prior information for sparsely
answered items (Mislevy, 1988) remains to be examined.

Several limitations should be acknowledged. First, the evidence comes
from one item bank, one learner population and one calibration, and the
bank informed the design, from the embedding model and the form of the
scores to the adapted models' tasks and checkpoint, the content groups
and the factor analysis, so no result is an independent test. Second,
the content criterion is the platform's filing of the items, which
shares the item text with the scores and merges some distinctions, such
as multiplication and division, so it cannot validate names that share
its targets; the written-division criterion separates those two, but it
marks notation. Third, the response evidence is retrospective, and the
uses were judged by their agreement with the platform's filing, without
measuring experts' time or decisions. Finally, the reassignment
references, the fixed example, the written-division criterion, the
matched keyword sets, the restriction and removal fits, the directions
without names and the evaluated uses were added after the other results
were known and are exploratory. An independent criterion, such as
educators' judgments of the operation an item requires, recorded before
they see the scores, is the natural next test of individual names. Once
names are validated, partially confirmatory factor analysis (PCFA; J.
Chen, 2020; J. Chen et al., 2021) offers the modeling step that follows,
in which the validated names specify some loadings of the scores, the
data inform the rest, and a joint model with responses could let the
scores serve as auxiliary information where responses are few. As a
whole, these findings indicate that named embedding scores can be
validated with the ordinary tools of measurement, provided that each
claim is matched with the perspective and object it concerns and its
evidence is judged against what an exchanged interpretation would give.

\section{References}\label{references}

\protect\phantomsection\label{refs}

\end{document}